\documentclass{article}

\usepackage[T1]{fontenc}
\usepackage{microtype}
\usepackage{graphicx}
\usepackage{booktabs}
\usepackage{amsmath}
\usepackage{amssymb}
\usepackage{hyperref}

\newif\ifpreprint
\preprinttrue
\ifpreprint
\usepackage[preprint]{icml2027}
\hypersetup{pdfsubject={}, pdfauthor={Ayan Chatterjee}}
\else
\usepackage{icml2027}
\fi
\usepackage{amsthm}
\usepackage[capitalize,noabbrev]{cleveref}
\theoremstyle{plain}
\newtheorem{theorem}{Theorem}
\newtheorem{proposition}{Proposition}

\newcommand{\clustergfm}{ClusterGFM}

\icmltitlerunning{Cluster Structure and Transfer Across Graphs}

\begin{document}

\twocolumn[
\icmltitle{Cluster Structure Predicts and Improves Transfer Across Graphs}

\begin{icmlauthorlist}
\icmlauthor{Ayan Chatterjee}{bioclarity,iitbbs}
\end{icmlauthorlist}
\icmlaffiliation{bioclarity}{BioClarity AI, Inc., Delaware, USA}
\icmlaffiliation{iitbbs}{School of Electrical and Computer Sciences, Indian Institute of Technology Bhubaneswar, India}
\icmlcorrespondingauthor{Ayan Chatterjee}{ayanchatterjee@iitbbs.ac.in}

\icmlkeywords{graph foundation models, clustering, prototypes, label shift, transfer learning, few-shot learning}

\vskip 0.3in
]

\printAffiliationsAndNotice{}

\begin{abstract}
Graph foundation models (GFMs) must classify the nodes of graphs they were not trained on, from a few labels per class. We show that cluster structure helps them in two places, at test time and in pretraining, and that in both what counts is whether the clusters follow the new graph's classes. At test time, we treat the clusters of the target graph, found without labels, as domains under label shift. We prove that re-weighting a model's posterior by the class prior of its cluster is then at least as accurate as both the model and the purity of the clusters, with a gain bounded by how much the clusters depend on the classes. Cluster-prior inference (CPI), a training-free step built on this result, runs after any model that outputs class scores. With every confirmatory test registered before it was run, CPI raised the few-shot accuracy of GraphAny, a published GFM, by 1.9 points over 16 graphs with up to 2.4 million nodes (95\% CI 0.8 to 3.1, better on 13; 7.5 points on ogbn-arxiv) and that of four simpler models by 1.7 to 3.7 points. The gain grew with the class dependence of the clusters, as the bound predicts. In pretraining, raising the weight of a prototype loss shared across source graphs raised accuracy on 12 held-out graphs by 4.5 points on average, but the change on each graph followed the change in agreement between its clusters and its classes (Spearman 0.82), not the change in how tight the clusters were (0.09). Shuffled clusters lowered every model's accuracy under CPI, and frozen encoders like ours still trail their own input features on average.
\end{abstract}

\section{Introduction}
\label{sec:intro}

A graph foundation model (GFM) should work on a graph it was not trained on. That is hard because graphs share so little: one has bag-of-words features and citation edges, another has product reviews and co-purchases, and the classes differ every time \citep{mao2024position,wang2025survey}. Whatever a model learns on some graphs must still be useful on the next one.

Language models suggest one answer. They place related concepts together, in their input embeddings \citep{khatir2024aligned} and in the features that sparse autoencoders extract from them \citep{li2025geometry}, and classifiers trained on many classes pull each class into a tight group that persists for classes they have not seen \citep{galanti2022role}. If a graph model did the same for the nodes of a new graph, a handful of labels would be enough to name the groups. We turn this intuition into two hypotheses and test both.

\textbf{H1.} A frozen encoder transfers to a new graph to the extent that it places that graph's classes in separated clusters. \Cref{thm:fewshot} makes this precise for the prototype classifier: its few-shot error is bounded by the separation of class means relative to the spread within classes.

\textbf{H2.} The clusters of a new graph, found without labels, are a set of local class priors that any model can use at test time. Under a label-shift assumption, the Bayes rule given a node's cluster multiplies the model's posterior by the cluster's class prior. The refined rule is at least as accurate as both the model and the partition's purity, and its gain is bounded by how much the clusters depend on the classes (\cref{thm:prior}).

We test H1 with encoders that share inputs, network, optimizer and batches and differ only in the pretraining loss, each frozen and tested on a graph left out of pretraining. We test H2 with cluster-prior inference (CPI), a training-free step derived from \cref{thm:prior}, added to GraphAny \citep{zhao2025graphany}, the strongest published model in our benchmark, and to four other models on 16 graphs of up to 2.4 million nodes.

CPI differs from earlier ways of using a target graph without its labels. Label propagation and Correct \& Smooth pass predictions along edges and so assume that neighbors share a class \citep{zhou2003consistency,huang2021cs}; CPI passes nothing between nodes. Label-shift methods estimate one class prior for a whole target set \citep{saerens2002adjusting,lipton2018bbse}, or one for each value of a nuisance attribute recorded in the data \citep{sun2022ttlsa}; CPI estimates one per cluster that it finds itself, and \cref{thm:prior} says when that helps. We find the following.
\begin{itemize}
\item \textbf{Clusters of the target graph improve published models at test time.} CPI raises GraphAny by 1.9 points over 16 graphs (better on 13; 7.5 points on ogbn-arxiv) and four simpler models by 1.7 to 3.7 points, with no training. On GraphAny it beats label propagation and the cluster-mean rule we used before (\cref{sec:cpi}).
\item \textbf{The gain is predicted by the theory and comes from the clusters.} It rises with how much the clusters depend on the classes (Spearman 0.64 over 16 graphs) and peaks at an intermediate cluster size, the trade-off between \cref{thm:prior} and \cref{prop:estimate}. One result we did not foresee: with the true priors, shuffled clusters would change nothing, but with priors estimated from miscalibrated scores they cost every model accuracy.
\item \textbf{In pretraining, clusters transfer when they align with the new classes, not when they are tight.} Raising the weight of a shared prototype loss from 0 to 32 raises few-shot accuracy on held-out graphs by 4.5 points on average (\cref{sec:dose}). Across graphs, the gain follows the change in agreement between clusters and classes (Spearman 0.82), not the change in how tight the clusters are (0.09), as \cref{thm:fewshot} predicts; within 11 of 12 graphs, embeddings whose clusters agree better with the classes are more accurate (\cref{sec:quality}). Label-free cluster quality is a weaker guide to transfer than agreement with the classes.
\end{itemize}
Every confirmatory test was fixed in writing before it was run, and design choices were made on label draws that are not used for any reported test. Frozen encoders like ours still do worse on average than the raw input features, by 5.7 points at best; we report this, and the other negative results, alongside the positive ones (\cref{sec:negative}).

\section{Related Work}
\label{sec:related}

\paragraph{Clusters in learned representations.}
\citet{park2025geometry} show that large language models represent categorical concepts as polytopes, and test this on more than 900 WordNet concepts in Gemma and LLaMA-3. \citet{sakata2025entity} find that mentions of the same entity cluster together inside language models, and \citet{sakata2026hierarchical} that parent--child relations between concepts can be decoded linearly. \citet{khatir2024aligned} report groups that match human categories in the input embeddings of several language models. \citet{huh2024platonic} argue more generally that networks are converging on the same notion of which inputs are similar.

In classifiers the effect is called neural collapse: late in training, the features of each class shrink towards their mean \citep{papyan2020neuralcollapse}. \citet{galanti2022role} show that the collapse extends to unseen classes and use it to explain why simple classifiers on frozen features do well with few labels. \citet{westerhoff2025imprint} draw on the same idea to build classifiers from cluster centers without any optimization.

\paragraph{Predicting transfer from class separation.}
In computer vision, transferability scores rank pretrained models for a target dataset without fine-tuning them. LogME uses the evidence of the target labels given the features \citep{you2021logme}, GBC the overlap between class-wise Gaussians \citep{pandy2022gbc}, and \citet{wang2023ncti} the distance of the target features from neural collapse. Our analysis of cluster quality asks the same question of encoders moved between graphs.

\paragraph{Graph foundation models.}
One family of GFMs describes nodes in text and encodes them with a language model, which gives all graphs the same feature space \citep{liu2024ofa,chen2024textspace}. Others do without text. GraphAny solves linear GNNs in closed form on each new graph and learns how to combine them \citep{zhao2025graphany}; \citet{finkelshtein2025equivariance} derive layers that are equivariant to permutations of nodes and labels and invariant to permutations of features; AnyGraph routes graphs to a mixture of experts \citep{xia2024anygraph}; and GCOPE joins the source graphs during pretraining through coordinators \citep{zhao2024gcope}. \citet{wang2025survey} and \citet{wang2025transferability} survey the field.

Closest to our work are models with a discrete vocabulary or prototypes. GFT treats computation trees as tokens \citep{wang2024gft}. GFM-UC selects subgraph prototypes on the source graphs and is then fine-tuned to cluster a target graph \citep{han2026gfmuc}. Codebooks on graphs are prone to collapse, where few codes are used \citep{zhai2026rgvq}, and \citet{li2025twofacets} describe a related loss of semantic separability in GFMs built on vector quantization. We use soft, balanced assignments and measure how the bank is used on graphs outside the pretraining set.

\paragraph{Clusters, label shift and transduction.}
The cluster assumption, that decision boundaries should avoid dense regions, underlies much of semi-supervised learning \citep{chapelle2002cluster,zhou2003consistency}, and \citet{rigollet2007cluster} bounds the error of classifiers that use it. Few-shot methods that use the unlabeled query set propagate labels over a similarity graph \citep{liu2019tpn} or maximize mutual information between queries and predicted labels \citep{boudiaf2020tim}. On graphs, Correct \& Smooth propagates the predictions of a simple model along edges \citep{huang2021cs}. Label-shift adaptation re-weights a classifier's outputs by a class prior estimated on the unlabeled target set \citep{saerens2002adjusting,lipton2018bbse,alexandari2020mlls}, and \citet{sun2022ttlsa} extend it to the joint distribution of labels and a known nuisance attribute. On graphs, Pair-Align corrects label shift between a source and a target graph during training \citep{liu2024pairalign}, and TSA re-weights neighbors at test time to align graph structure \citep{hsu2025tsa}. Our test-time step treats each label-free cluster of the target graph as its own domain under label shift. We found no earlier method that estimates class priors on clusters found without labels, or a guarantee in terms of their purity and class dependence. Edges enter only through the node inputs that are clustered; predictions are not passed between neighbors, so the step does not assume that neighbors share a class, and it needs neither the source data nor the model's parameters.

\paragraph{Evaluation.}
Simple baselines are often strong on graphs. On the industrial datasets of GraphLand, gradient-boosted trees with graph-based features were sometimes very strong, and the general-purpose GFMs tested were not competitive \citep{bazhenov2025graphland}. \citet{yu2026evaluating} benchmark eight GFMs across both topic and format shifts. We therefore report the unpretrained input features as a baseline throughout.

\section{Why Cluster Structure Matters for Transfer}
\label{sec:theory}

A frozen model meets a new graph with $n$ nodes, classes $y_i\in[C]$ and $k$ labeled nodes per class. We state two hypotheses and the results behind them. Proofs are in \cref{app:proofs}, and a Monte Carlo check of each bound is in \cref{app:check}.

\paragraph{H1: an encoder transfers as far as it clusters the new graph's classes.}
Take two classes with embeddings $x\sim\mathcal{N}(\mu_a,\Sigma)$ and $\mathcal{N}(\mu_b,\Sigma)$ in $\mathbb{R}^d$, $\delta=\mu_a-\mu_b$. The prototype classifier averages $k$ support embeddings per class and assigns $x$ to the nearer mean.

\begin{theorem}[Few-shot error and class separation]
\label{thm:fewshot}
The probability that a query of class $a$ is assigned to $b$ is at most $V/(V+\lVert\delta\rVert^4)$, with
\[
V=4\left(1+\tfrac1k\right)\delta^\top\Sigma\delta+\left(\tfrac8k+\tfrac4{k^2}\right)\operatorname{tr}(\Sigma^2).
\]
With $C$ classes, the error on class $a$ is at most the sum of these terms over $b\neq a$.
\end{theorem}

For $\Sigma=\sigma^2 I$ the bound depends on the data only through $r=\lVert\delta\rVert^2/\sigma^2$, the separation of the class means relative to the spread within a class, and on $d/k$. The pretraining graphs enter only through the geometry they leave on the new graph. The theorem is close to a result of \citet{cao2020shots}. For us it gives two predictions: within a graph, embeddings with better separated classes should be more accurate (\cref{sec:quality}); and a loss that pushes harder towards clusters should transfer better, provided the clusters it forms on unseen graphs follow the classes (\cref{sec:dose}).

\paragraph{H2: a label-free partition of the new graph is a set of local class priors.}
Partition the nodes into clusters $c_i$ without labels, and let $\pi$ and $\pi_c$ be the class distributions of the graph and of cluster $c$. A base model gives scores $s_i$ and a posterior $p_i=\mathrm{softmax}(s_i/T)$.

\textbf{Assumption A} (cluster-blind errors): $P(s_i\mid y_i,c_i)=P(s_i\mid y_i)$. This is the label-shift assumption \citep{saerens2002adjusting,lipton2018bbse} with clusters in the role of domains.
\textbf{Assumption B} (calibration): $p_i(y)\propto P(s_i\mid y)\rho(y)$ for the prior $\rho$ that the model assumes; a model given $k$ labels of every class assumes $\rho$ uniform.

\begin{proposition}
\label{prop:bayes}
Under A and B, $P(y_i=y\mid s_i,c_i=c)\propto p_i(y)\,\pi_c(y)/\rho(y)$.
\end{proposition}

Call this posterior $q_i$. Let $\mathrm{Pur}=\sum_c \frac{n_c}{n}\max_y\pi_c(y)$ be the purity of the partition and $\mathrm{Dep}=\sum_c\frac{n_c}{n}\mathrm{TV}(\pi_c,\pi)$ its dependence on the classes.

\begin{theorem}[Cluster priors]
\label{thm:prior}
Under A and B with $\rho=\pi$:
(a) $\mathrm{Acc}(\arg\max q)\ge\max\{\mathrm{Acc}(\arg\max p),\ \mathrm{Pur}\}$;
(b) $\mathrm{Acc}(\arg\max q)-\mathrm{Acc}(\arg\max p)\le 4\,\mathrm{Dep}$, so a partition independent of the classes gives no gain;
(c) refining the partition never lowers $\mathrm{Acc}(\arg\max q)$.
\end{theorem}

\begin{proposition}[Estimated priors]
\label{prop:estimate}
If $\hat q$ uses estimates $\hat\pi_c$ in place of $\pi_c$, then $\mathrm{Acc}(\arg\max q)-\mathrm{Acc}(\arg\max\hat q)\le 4\sum_c \frac{n_c}{n}\mathrm{TV}(\hat\pi_c,\pi_c)$.
\end{proposition}

Under A, $\pi_c$ is the maximizer of the likelihood of the base outputs in cluster $c$, which EM finds without labels \citep{saerens2002adjusting,alexandari2020mlls}. Its error shrinks like $n_c^{-1/2}$. Theorem~\ref{thm:prior}(c) and Proposition~\ref{prop:estimate} then pull in opposite directions as clusters get smaller, so accuracy should peak at an intermediate cluster size. Theorem~\ref{thm:prior}(b) also separates the prior rule from adding a cluster's mean score to each node, the rule we tried first. With the true priors, a cluster whose class mix equals the graph's is left unchanged by the prior rule, while the mean rule moves every node in it towards the classes the model over-predicts. We therefore expected the mean rule, but not the prior rule, to lose on heterophilous graphs (\cref{sec:cpi}).

The assumptions are idealizations. A fails when a model makes the same error throughout a region of input space, and B holds only roughly for any temperature. We therefore test the predictions of the theory, not its assumptions.

\section{Method}
\label{sec:method}

\paragraph{Setting.}
We have source graphs $G_s=(A_s,X_s)$ whose features $X_s\in\mathbb{R}^{n_s\times f_s}$ differ in dimension and meaning, and a target graph $G_T$ that plays no part in pretraining, with or without labels. After pretraining the encoder is frozen. On $G_T$ we receive $k$ labeled nodes per class and classify the rest.

\paragraph{Common inputs.}
One encoder needs one input space. For each graph we normalize the rows of $X$, center them and keep the top 32 principal components $Z$, ordered by variance and divided by a single constant. The sign of a component is arbitrary, so we flip each one to have non-negative skewness. With the normalized adjacency $\hat A=\tilde D^{-1/2}(A+I)\tilde D^{-1/2}$, where $\tilde D$ is the degree matrix of $A+I$, the input of a node is its row of
\begin{equation}
[\,Z,\ \hat A Z,\ \hat A^2 Z,\ S\,]\in\mathbb{R}^{n\times 98},
\end{equation}
with $\hat A Z$ and $\hat A^2 Z$ rescaled in the same way and $S$ holding the standardized log-degree and log mean neighbor degree. Column $j$ of $Z$ is the $j$-th direction of variance of that graph, whatever it means there; nothing aligns the meaning of columns between graphs. All methods except the GCN baseline receive these inputs.

\paragraph{Encoder and prototypes.}
The encoder is an MLP with two hidden layers of 256 units and GELU activations. It maps each node to a unit vector $z\in\mathbb{R}^{64}$. Next to it we keep a bank $P$ of $K=64$ unit-norm prototypes. Both are shared by all source graphs.

A pretraining step picks a source graph at random, samples up to 256 of its nodes, and makes two views of each. The first view is the node's input with feature dropout and Gaussian noise. The second is treated the same way but starts, with probability one half, from a random neighbor of the node. Both views and all negatives come from one graph, so the encoder cannot lower the loss by recognizing which graph a node belongs to.

\paragraph{\clustergfm{}.}
Let $z_i$ and $z_i'$ be the embeddings of the two views in a batch of $B$ nodes. The loss is
\begin{equation}
\mathcal{L}=\mathcal{L}_{\mathrm{NCE}}+\lambda\,\mathcal{L}_{\mathrm{proto}},\qquad \lambda=1,
\end{equation}
where $\mathcal{L}_{\mathrm{NCE}}$ is the symmetric InfoNCE loss \citep{oord2018cpc}. The second term follows SwAV \citep{caron2020swav}. The scores $z_i^\top P$ are turned into soft assignments $q_i$ by three Sinkhorn iterations, which push every prototype towards an equal share of the batch. Each view then has to predict the assignment of the other:
\begin{equation}
\mathcal{L}_{\mathrm{proto}}=-\frac{1}{2B}\sum_{i=1}^{B}\left(q_i^\top\log p_i'+q_i'^\top\log p_i\right),
\end{equation}
with $p_i=\mathrm{softmax}(P^\top z_i/0.1)$ for prototypes stored as the columns of $P$. The same 64 prototypes must serve every source graph, and the balancing step keeps any one graph from collapsing onto a few of them.

\paragraph{Alternative objectives.}
Three more encoders change only the loss. \emph{InfoNCE} drops $\mathcal{L}_{\mathrm{proto}}$. \emph{VQ} replaces it with the codebook and commitment losses of VQ-VAE \citep{oord2017vqvae} on a bank of the same size, so that each node is tied to its single nearest prototype. \emph{SupCon} uses the supervised contrastive loss \citep{khosla2020supcon} with the labels of the source graphs and no bank; it is the only one of the four that sees any labels in pretraining.

\paragraph{Classifying the target graph.}
We average the embeddings of the $k$ labeled nodes of each class, normalize the mean, and give every other node the class with the highest cosine similarity, as in prototypical networks \citep{snell2017protonet}. Nothing is trained on $G_T$.

\subsection{Cluster-Prior Inference}
\label{sec:cpimethod}
Cluster-prior inference (CPI) is a training-free step that runs after any model that outputs class scores for the nodes of the target graph. It applies Proposition~\ref{prop:bayes} with estimated priors.
\begin{enumerate}
\item \emph{Partition.} Run cosine $k$-means on the 98-dimensional inputs of the target graph with $K=\mathrm{round}(n/m)$ clusters, from $J$ random starts. No labels are used.
\item \emph{Base posterior.} Standardize each node's scores across classes and set $p_i=\mathrm{softmax}(s_i/T)$. With $k$ labels per class the assumed prior $\rho$ is uniform.
\item \emph{Priors.} For each partition, estimate $\pi_c$ by EM \citep{saerens2002adjusting}: $q_i\propto p_i\,\pi_{c_i}$, then $\pi_c\leftarrow(\sum_{i\in c}q_i+\alpha\bar\pi)/(n_c+\alpha)$, with support nodes fixed to their labels. The Dirichlet term of strength $\alpha$ pulls small clusters towards $\bar\pi$, which is either uniform or the same EM run on the whole graph.
\item \emph{Predict.} $\hat y_i=\arg\max_y\,\log p_i(y)+\frac1J\sum_{j}\log\pi^{(j)}_{c^{(j)}_i}(y)$.
\end{enumerate}
The cost is one $k$-means run per graph, shared by all label draws, and a few passes over an $n\times C$ matrix per draw. CPI has six settings, all fixed on the development split (\cref{app:grid}): $T=2$, $m=64$, $\alpha=10$, $J=5$, 10 EM steps and a uniform $\bar\pi$. The number of clusters is capped at 4096, so on ogbn-products a cluster has about 600 nodes.

\section{Experimental Setup}
\label{sec:setup}

\paragraph{Graphs.}
We use 12 public node-classification graphs: Cora, CiteSeer and PubMed \citep{yang2016planetoid}; Amazon Photo and Computers, Coauthor CS and Coauthor Physics \citep{shchur2018pitfalls}; Wiki-CS \citep{mernyei2020wikics}; and Cornell, Texas, Wisconsin and Actor in the versions of \citet{pei2020geomgcn}. They have between 183 and 34{,}493 nodes, and the share of edges that join nodes of the same class runs from 0.06 to 0.93 (\cref{tab:data}). Each is held out in turn while an encoder is pretrained on the other 11. Four larger graphs are used only as targets: Flickr and Reddit2 \citep{zeng2020graphsaint}, ogbn-arxiv and ogbn-products \citep{hu2020ogb}, with 89 thousand to 2.4 million nodes. For them the encoder is pretrained on all 12 small graphs.

\paragraph{Protocol.}
For each $k\in\{1,3,5\}$ we draw random sets of $k$ labeled nodes per class and test on all remaining nodes. Classes with fewer than 10 nodes are left out for every method. Results are averaged over draws, $k$ and pretraining seeds, so the graph is the unit of analysis; tests are two-sided Wilcoxon signed-rank tests over graphs, with percentile bootstrap intervals. The study ran in batches. A first study on CPU (5 pretraining seeds, draws 0--9, 11 targets; Physics only as a source) had one pre-specified test. All later experiments use pretraining seeds 100--109 and draws 100--119 (100--109 on the large graphs), and every confirmatory test was written down, with its prediction, before the run. Draws 0--9 are a development split; all design choices for CPI were made on them.

\paragraph{Base models for CPI.}
GraphAny \citep{zhao2025graphany} with its released ogbn-arxiv checkpoint (the Wisconsin checkpoint on ogbn-arxiv itself) has the highest mean accuracy over the 12 small graphs of the three published GFMs in our benchmark (56.9, against 49.2 for GraphPFN; \cref{app:bench}). We also use four simpler models: the prototype classifier on the raw inputs and on the \clustergfm{} embedding, logistic regression on the inputs, which is close to SGC \citep{wu2019sgc}, and a two-layer GCN \citep{kipf2017gcn} on the original features trained on the support labels for 100 epochs. GraphPFN \citep{eremeev2026graphpfn} and GILT \citep{ma2025gilt} appear in the benchmark (\cref{app:bench}) but are not CPI base models.

\paragraph{Measuring cluster quality.}
We run $k$-means on the target embeddings with as many clusters as classes. NMI compares these clusters with the classes; \texttt{sil\_km} is the cosine silhouette of the clusters themselves and uses no label. The silhouette of the true classes and the ratio of within-class to between-class scatter (NC1, lower is better) use the labels directly. For a prototype bank we report the perplexity of the node distribution over prototypes (64 when all are used equally).

\paragraph{Statistics.}
Hyperparameters of the encoders (\cref{app:hp}) were fixed before the first run and never tuned on target accuracy. The CPI hyperparameters were chosen on the development split by a rule fixed in advance: the best mean gain over the five base models and the 12 small graphs (\cref{app:grid}). Secondary tests within a family are Holm-corrected.

\section{Results}
\label{sec:results}

\subsection{H1: Shared Prototypes Improve Transfer}
\label{sec:proto}

\begin{table}[t]
\caption{Pretraining objectives on the 12 held-out small graphs (10 seeds, draws 100--119), in accuracy points averaged over $k$. ``+ inputs'': the embedding joined to its own inputs. The first row is the pre-specified test.}
\label{tab:replicate}
\centering\small\setlength{\tabcolsep}{3pt}
\resizebox{\columnwidth}{!}{\begin{tabular}{llrrrr}
\toprule
Method & Compared with & Diff. & 95\% CI & $p$ & Wins \\
\midrule
ClusterGFM & InfoNCE & $+1.3$ & $[+0.8, +1.8]$ & 0.001 & 11/12 \\
ClusterGFM & VQ & $+1.0$ & $[+0.7, +1.4]$ & $<$0.001 & 12/12 \\
ClusterGFM & SupCon & $+1.1$ & $[-3.0, +5.3]$ & 0.733 & 5/12 \\
ClusterGFM & Untrained encoder & $-2.9$ & $[-8.3, +2.6]$ & 0.301 & 3/12 \\
ClusterGFM & Raw inputs & $-9.1$ & $[-14.4, -3.3]$ & 0.016 & 3/12 \\
\midrule
ClusterGFM + inputs & InfoNCE + inputs & $+0.4$ & $[+0.2, +0.6]$ & 0.037 & 9/12 \\
ClusterGFM + inputs & Untrained + inputs & $-1.6$ & $[-4.3, +1.1]$ & 0.467 & 3/12 \\
ClusterGFM + inputs & Raw inputs & $-1.9$ & $[-4.4, +0.8]$ & 0.467 & 3/12 \\
\bottomrule
\end{tabular}
}
\end{table}

Adding the prototype loss to contrastive pretraining raised accuracy on held-out graphs by 1.3 points (95\% CI 0.8 to 1.8, $p=0.001$, better on 11 of 12 graphs; \cref{tab:replicate}). This replicates, with new seeds, new label draws and a twelfth target, the pre-specified test of our first study ($+1.0$, CI 0.4 to 1.6, $p=0.014$, 9 of 11). \clustergfm{} also beat VQ, which has a bank of the same size but ties each node to one prototype, on all 12 graphs ($+1.0$), and it spread the nodes of unseen graphs over its prototypes more evenly (perplexity 52.0 against 43.4, higher on 12 of 12), so the shared bank did not collapse on new graphs. The gain did not grow with the number of source graphs (1, 3 or 6 sources: $+1.5$, $+0.9$, $+1.2$) and did not depend on the number of prototypes ($K=16$ to 1024: $+0.9$ to $+1.2$).

\subsection{H1: Dose-Response in the Weight of the Prototype Term}
\label{sec:dose}

\begin{figure*}[t]
\centering
\includegraphics[width=\textwidth]{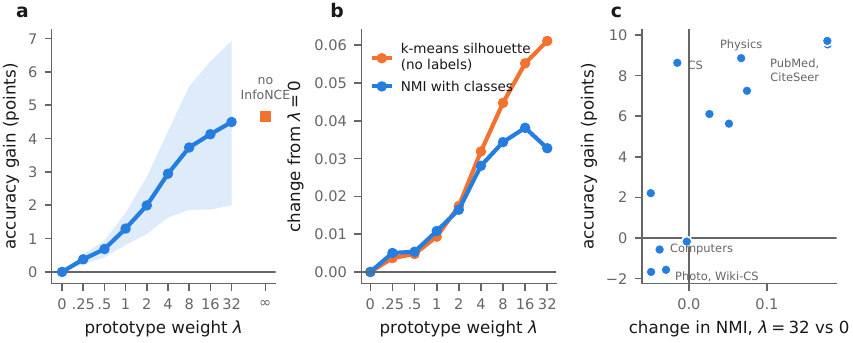}
\caption{\textbf{More pressure towards clusters gives better transfer where the clusters follow the classes.} (a) Accuracy on held-out graphs relative to InfoNCE ($\lambda=0$), mean over 12 graphs with a 95\% bootstrap band; the square is the prototype term without InfoNCE. (b) Change in the label-free silhouette of $k$-means clusters and in their agreement with the classes (NMI). (c) Per graph, the change in accuracy from $\lambda=0$ to 32 against the change in NMI.}
\label{fig:dose}
\end{figure*}

If clustering is what transfers, more of it should transfer more. We pretrained with $\lambda\in\{0,0.25,\dots,32\}$ and with the prototype term alone, 10 seeds each (\cref{fig:dose}, \cref{tab:dose}). Mean accuracy rose steadily from 45.1 at $\lambda=0$ to 49.6 at $\lambda=32$ ($+4.5$, CI 2.0 to 6.9) and 49.8 without InfoNCE. Both pre-registered tests held: the within-graph correlation between $\lambda$ and accuracy was positive (mean Spearman 0.41, positive on 8 of 12, $p=0.031$), and $\lambda=4$ beat $\lambda=0$ by 3.0 points (CI 1.6 to 4.2, $p=0.007$).

On four graphs accuracy fell with $\lambda$: Photo, Computers, Wiki-CS and Actor. The label-free silhouette of $k$-means clusters rose on all 12 graphs, so the encoder formed tighter clusters everywhere. On those four, however, the clusters agreed less with the classes as $\lambda$ grew. Across graphs, the change in accuracy followed the change in NMI (Spearman 0.82, same direction on 10 of 12; the exceptions are Cora and Coauthor CS, where NMI fell slightly and accuracy rose; \cref{fig:dose}c) and not the change in the label-free silhouette (0.09). We did not predict this split; it is the distinction \cref{thm:fewshot} draws between class separation and cluster structure in general. The registered within-graph test agrees: over the 80 encoders trained with a prototype term, accuracy correlated with NMI on 10 of 12 graphs (mean 0.52, $p=0.002$), with the silhouette of the true classes on 11 (0.70, $p=0.002$), and with the label-free silhouette on 8 (0.41, $p=0.027$).

\subsection{H1: Cluster Quality Tracks Few-Shot Accuracy}
\label{sec:quality}

Over the 41 embeddings of each graph (four objectives with 10 seeds each, and the raw inputs), embeddings of a graph whose $k$-means clusters agree better with its classes give higher few-shot accuracy, on 11 of 12 graphs (mean within-graph Spearman 0.62, $p<0.001$); the silhouette of the true classes gives 0.63 (11 of 12, $p=0.003$). The label-free silhouette, which could be computed before any label is seen, is weaker (0.37, 10 of 12, $p=0.012$). Pooled over graphs the correlation is higher still, but part of that only says that some graphs are easier than others. The first study gave the same picture (\cref{tab:h1}).

\subsection{H2: Cluster Priors Improve Published and Simple Models}
\label{sec:cpi}
\begin{table*}[t]
\caption{CPI on the test draws of all 16 graphs, accuracy (\%) averaged over graphs and $k$. ``Diff.'' is CPI minus the base model, with a 95\% bootstrap interval over graphs, a Wilcoxon $p$ (Holm-corrected except for the primary test, GraphAny) and the number of graphs on which CPI was better. The last four columns give, for the same base model, the mean change from CPI with clusters shuffled within the graph, from re-weighting by the graph-wide EM prior alone, from adding each cluster's mean score (our earlier rule), and from label propagation ($\alpha=0.8$).}
\label{tab:cpi}
\centering\small\setlength{\tabcolsep}{4pt}
\begin{tabular}{lrrrrrrrrrr}
\toprule
& & & \multicolumn{4}{c}{CPI minus base} & \multicolumn{4}{c}{other steps minus base} \\
\cmidrule(lr){4-7}\cmidrule(lr){8-11}
Base model & Base & +CPI & Diff. & 95\% CI & $p$ & Wins & Shuffled & Global & Mean & LP \\
\midrule
GraphAny & 51.3 & 53.2 & $+1.9$ & $[+0.8, +3.1]$ & 0.008 & 13/16 & $-8.9$ & $-15.6$ & $+1.4$ & $0.0$ \\
Raw inputs & 49.6 & 51.3 & $+1.7$ & $[+0.9, +2.5]$ & 0.006 & 12/16 & $-1.3$ & $-5.6$ & $+0.7$ & $+2.2$ \\
ClusterGFM & 44.1 & 47.8 & $+3.7$ & $[+2.4, +5.2]$ & 0.001 & 15/16 & $-0.8$ & $-5.1$ & $+1.7$ & $+2.6$ \\
SGC (log.\ reg.) & 44.8 & 48.5 & $+3.7$ & $[+2.5, +4.8]$ & 0.001 & 14/16 & $-11.7$ & $-16.1$ & $+2.1$ & $+2.7$ \\
GCN & 41.1 & 43.6 & $+2.5$ & $[+0.9, +4.5]$ & 0.010 & 13/16 & $-14.9$ & $-17.9$ & $+1.0$ & $+1.1$ \\
\bottomrule
\end{tabular}

\end{table*}

\begin{figure*}[t]
\centering
\includegraphics[width=\textwidth]{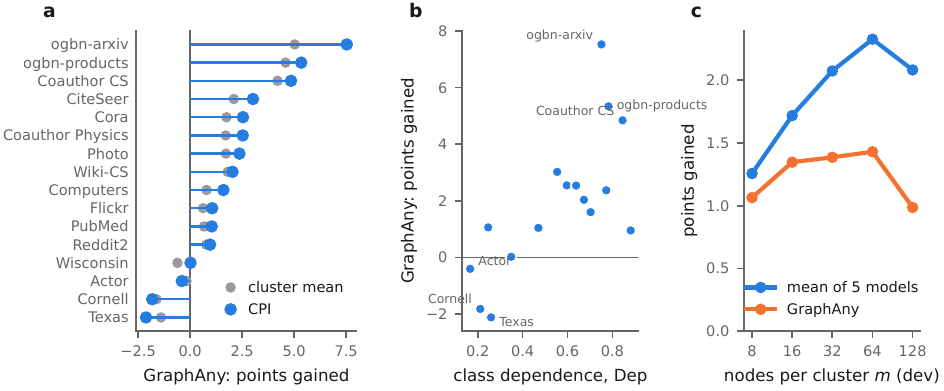}
\caption{\textbf{Cluster priors help GraphAny where the clusters depend on the classes.} (a) Points gained by GraphAny on each test graph from CPI and from the cluster-mean rule. (b) The gain against the class dependence $\mathrm{Dep}$ of the CPI partition, measured with the test labels (Spearman 0.64). (c) Mean gain on the development split as a function of the number of nodes per cluster, with all other settings at the registered values.}
\label{fig:cpi}
\end{figure*}

CPI was run with the rule chosen on the development split ($T=2$, $m=64$, $\alpha=10$, $J=5$, 10 EM steps, prior centred on uniform; \cref{app:grid}), which was registered before any test draw was scored. On the 16 test graphs it raised GraphAny's mean accuracy from 51.3 to 53.2, by 1.9 points (95\% CI 0.8 to 3.1, $p=0.008$, better on 13 of 16), the pre-registered primary test (\cref{tab:cpi}). The largest gains were on the two OGB graphs, from 20.2 to 27.7 on ogbn-arxiv and from 19.8 to 25.1 on ogbn-products (\cref{fig:cpi}a, \cref{tab:cpipergraph}). All four secondary tests held after Holm correction: CPI improved the raw inputs by 1.7 points (12 of 16), the \clustergfm{} embedding by 3.7 (15 of 16), logistic regression by 3.7 (14 of 16) and GCN by 2.5 (13 of 16). On GraphAny it also beat the cluster-mean rule we had used before, by 0.5 points (13 of 16, $p_{\mathrm{Holm}}=0.010$).

\paragraph{The gain comes from the clusters.}
Shuffling the cluster labels within each graph keeps the cluster sizes and the EM step but breaks the link between clusters and inputs. We had registered that this control would not help. It made every base model worse, GraphAny by about 9 points, logistic regression by 11.7 and GCN by 14.9. This is more than \cref{thm:prior}(b) allows for a partition that does not depend on the classes, which is no change at all, and it is the estimation error of \cref{prop:estimate} instead. With a random partition the true priors are close to $\pi$, but EM on miscalibrated scores (Assumption B fails) drives each small cluster's estimate towards the classes the model already over-predicts, and the shuffled run multiplies that bias into every node. Models with flat scores, the raw inputs and \clustergfm{}, lost about one point; models with confident scores lost much more. Re-weighting by the graph-wide EM prior alone, one cluster per graph, was harmful for the same reason; on the development split it sometimes collapsed onto a single class at $k=1$. CPI is therefore not a safe default with uninformative clusters. With one $k$-means start instead of five, GraphAny gained only 1.0 point ($p=0.16$).

\paragraph{The gain follows the class dependence of the clusters.}
Across the 16 graphs, GraphAny's gain rose with $\mathrm{Dep}$, the quantity that bounds it in \cref{thm:prior}(b) (Spearman 0.64, $p=0.007$, the registered test; 0.69 for the mean gain of the five models; \cref{fig:cpi}b). GraphAny lost on three graphs, Actor, Cornell and Texas (by 0.4, 1.8 and 2.1 points), and these are three of the four graphs with the lowest dependence ($\mathrm{Dep}\le 0.26$); on the fourth, Flickr, it gained 1.1. The registered heterophily test asked whether CPI helps on average over the four heterophilous graphs and five models; it did ($+1.2$ points, while the mean rule gave $-0.2$), mainly through the weaker models (\clustergfm{} $+4.3$ on the four on average, logistic regression $+2.4$). On the development split the gain peaked at about 64 nodes per cluster for both GraphAny and the five-model mean, and fell off on both sides (\cref{fig:cpi}c), the trade-off between \cref{thm:prior}(c) and \cref{prop:estimate}.

\paragraph{Comparison with label propagation.}
Label propagation from the support nodes over the original edges, with the base scores as the starting point, is the standard way to add graph structure at test time \citep{zhou2003consistency,huang2021cs}. For GraphAny CPI beat it by 1.7 and 2.0 points ($\alpha=0.5$ and 0.8). For the models that see no edges, the comparison was close: on the raw inputs, propagation with $\alpha=0.8$ was 0.5 points better than CPI on average (not significant; CPI was better on only 4 of 16), and it was clearly better on Reddit2 (68.2 against 58.1). The two steps use different information, the edges and the input geometry, and we did not test combining them.

\subsection{What Did Not Work}
\label{sec:negative}

\paragraph{Frozen encoders do not beat their own inputs on average.}
Over the 12 small graphs the raw inputs score 55.5 with the prototype classifier, \clustergfm{} 46.4 and the prototype term alone 49.8 (\cref{tab:dose}). Pretraining wins only on the three graphs with mean degree above 30 (Photo, Computers, Wiki-CS), by 4.3 to 6.7 points for \clustergfm{}. In a pre-registered test this advantage shrank as we removed edges from those three graphs, on all three, as a density explanation predicts (\cref{app:bench}). On the large graphs the same prediction held for Flickr, ogbn-arxiv and Reddit2 and failed for ogbn-products.

\paragraph{Longer pretraining reverses the gain from prototypes.}
With 20{,}000 steps and 1024 hidden units, \clustergfm{} falls 1.4 to 2.6 points behind InfoNCE (0.4 with 256 units). In the two wide settings its clusters also agree less with the target classes than those of InfoNCE (NMI lower on 12 and 11 of 12 graphs), so this, too, is the direction \cref{thm:fewshot} predicts: what counts is alignment with the new graph's classes, not clustering as such.

\paragraph{A clustering term in the loss of a published GFM.}
We retrained the node-classification path of GILT \citep{ma2025gilt} on 14 text-attributed graphs whose node text was encoded by one sentence encoder, in five folds that keep related graphs together. With inputs projected by one PCA shared across graphs, adding shared prototypes lowered few-shot accuracy by 1.6 points ($p=0.08$); with a PCA per graph it changed accuracy by $+0.2$. We had predicted that a shared input space would make prototypes more useful. The difference went the other way ($-1.8$, $p=0.035$).

\paragraph{One encoder per cluster of source subgraphs.}
Grouping the Leiden communities of the source graphs into concepts and training one encoder per concept was no better than training the same number of encoders on random groups of nodes ($+0.3$ points, $p=0.42$) or of whole graphs. The gain over one encoder came from ensembling, not from the concepts.

\section{Discussion}
\label{sec:discussion}

The language-model analogy holds for graphs, but in a narrower form than its usual statement: clusters help a model on a new graph when they follow that graph's classes, and how tight they are does not matter by itself. Three conclusions follow, each with its condition.

\paragraph{Clusters are most useful when they are formed on the target graph.}
A pretraining objective can only form clusters on the source graphs, and whether they carry over to the classes of an unseen graph is not under its control. The same prototype loss raised accuracy on eight held-out graphs and lowered it on four, and longer, wider pretraining reversed the gain as the clusters drifted from the classes. This may be why cluster-forming objectives in GFMs give modest and uneven gains. Clusters found on the target graph itself avoid the problem, and \cref{thm:prior} turns them into priors whose value depends only on how much they depend on the classes. CPI made that usable for any model that outputs class scores, with no training and one $k$-means run per graph, and it helped most on ogbn-arxiv and ogbn-products, where the base models are weakest.

\paragraph{Judge a GFM objective by alignment, not by cluster tightness.}
Within graphs, accuracy followed the agreement of clusters with the classes more closely than the label-free silhouette (0.62 against 0.37), and across graphs only agreement predicted the effect of the prototype weight. Tighter clusters on an unseen graph are therefore weak evidence that an objective transfers.

\paragraph{CPI needs informative clusters and should not be used blindly.}
The guarantee is for the true priors. Once they are estimated from miscalibrated scores, only \cref{prop:estimate} applies, and the shuffled control showed how large that error can be: up to 15 points with a confident model. On graphs where the clusters carried little class information (Dep below about 0.26) CPI cost GraphAny up to 2.1 points, and Dep cannot be measured without labels. With one label per class, the graph-wide prior should not be re-estimated from the model's own outputs, as EM then collapses onto one class. For a frozen encoder like ours, the raw input features remain the better choice on sparse graphs.

\paragraph{Limitations.}
CPI was tested on one published GFM, GraphAny. For GraphPFN and GILT we have only the earlier cluster-mean rule, which raised GraphAny, GraphPFN and GILT by 1.0, 0.8 and 0.5 points, only the first significantly (\cref{app:bench}). Assumptions A and B are idealizations; we tested the predictions they imply, not the assumptions. All tasks are node classification with at most five labels per class, the encoders are MLPs, and the 12 small graphs were used to choose the CPI hyperparameters, on draws that no reported test uses.

\section*{Software and Data}
\ifpreprint
Code, per-run results, the plans written before each batch of experiments, and the scripts that produce every table and figure are at \url{https://github.com/ChatterjeeAyan/clustergfm}. All datasets are public.
\fi

\section*{AI Disclosure Statement}
Claude (Anthropic) was used to search and summarize the literature, derive and check the theoretical results, write the experiment and analysis code, run the experiments, and draft and revise this manuscript. The proofs were checked by Monte Carlo simulation (\cref{app:check}). Bibliographic records were checked against arXiv, Crossref, JMLR, NeurIPS proceedings and publisher pages, but most cited papers were consulted through their abstracts and were not read in full.

\section*{Impact Statement}
This paper presents work whose goal is to advance the field of machine learning. There are many potential societal consequences of our work, none of which we feel must be specifically highlighted here.

\bibliography{refs}

\begin{thebibliography}{55}
\providecommand{\natexlab}[1]{#1}
\providecommand{\url}[1]{\texttt{#1}}
\expandafter\ifx\csname urlstyle\endcsname\relax
  \providecommand{\doi}[1]{doi: #1}\else
  \providecommand{\doi}{doi: \begingroup \urlstyle{rm}\Url}\fi

\bibitem[Alexandari et~al.(2020)Alexandari, Kundaje, and
  Shrikumar]{alexandari2020mlls}
Alexandari, A., Kundaje, A., and Shrikumar, A.
\newblock Maximum likelihood with bias-corrected calibration is hard-to-beat at
  label shift adaptation.
\newblock In \emph{International Conference on Machine Learning}, 2020.
\newblock arXiv:1901.06852.

\bibitem[Bazhenov et~al.(2025)Bazhenov, Platonov, and
  Prokhorenkova]{bazhenov2025graphland}
Bazhenov, G., Platonov, O., and Prokhorenkova, L.
\newblock {GraphLand}: Evaluating graph machine learning models on diverse
  industrial data.
\newblock In \emph{Advances in Neural Information Processing Systems, Datasets
  and Benchmarks Track}, 2025.

\bibitem[Boudiaf et~al.(2020)Boudiaf, Ziko, Rony, Dolz, Piantanida, and
  Ben~Ayed]{boudiaf2020tim}
Boudiaf, M., Ziko, I.~M., Rony, J., Dolz, J., Piantanida, P., and Ben~Ayed, I.
\newblock Information maximization for few-shot learning.
\newblock In \emph{Advances in Neural Information Processing Systems}, 2020.
\newblock arXiv:2008.11297.

\bibitem[Cao et~al.(2020)Cao, Law, and Fidler]{cao2020shots}
Cao, T., Law, M.~T., and Fidler, S.
\newblock A theoretical analysis of the number of shots in few-shot learning.
\newblock In \emph{International Conference on Learning Representations}, 2020.
\newblock arXiv:1909.11722.

\bibitem[Caron et~al.(2020)Caron, Misra, Mairal, Goyal, Bojanowski, and
  Joulin]{caron2020swav}
Caron, M., Misra, I., Mairal, J., Goyal, P., Bojanowski, P., and Joulin, A.
\newblock Unsupervised learning of visual features by contrasting cluster
  assignments.
\newblock In \emph{Advances in Neural Information Processing Systems}, 2020.

\bibitem[Chapelle et~al.(2002)Chapelle, Weston, and
  Sch{\"o}lkopf]{chapelle2002cluster}
Chapelle, O., Weston, J., and Sch{\"o}lkopf, B.
\newblock Cluster kernels for semi-supervised learning.
\newblock In \emph{Advances in Neural Information Processing Systems 15}, 2002.

\bibitem[Chen et~al.(2024)Chen, Mao, Liu, Song, Li, Jin, Fatemi, Tsitsulin,
  Perozzi, Liu, and Tang]{chen2024textspace}
Chen, Z., Mao, H., Liu, J., Song, Y., Li, B., Jin, W., Fatemi, B., Tsitsulin,
  A., Perozzi, B., Liu, H., and Tang, J.
\newblock Text-space graph foundation models: Comprehensive benchmarks and new
  insights.
\newblock In \emph{Advances in Neural Information Processing Systems, Datasets
  and Benchmarks Track}, 2024.

\bibitem[Eremeev et~al.(2026)Eremeev, Platonov, Bazhenov, Babenko, and
  Prokhorenkova]{eremeev2026graphpfn}
Eremeev, D., Platonov, O., Bazhenov, G., Babenko, A., and Prokhorenkova, L.
\newblock {GraphPFN}: A prior-data fitted graph foundation model.
\newblock In \emph{International Conference on Machine Learning}, 2026.

\bibitem[Finkelshtein et~al.(2025)Finkelshtein, Ceylan, Bronstein, and
  Levie]{finkelshtein2025equivariance}
Finkelshtein, B., Ceylan, {\.I}.~{\.I}., Bronstein, M., and Levie, R.
\newblock Equivariance everywhere all at once: A recipe for graph foundation
  models.
\newblock In \emph{Advances in Neural Information Processing Systems}, 2025.

\bibitem[Galanti et~al.(2022)Galanti, Gy{\"o}rgy, and Hutter]{galanti2022role}
Galanti, T., Gy{\"o}rgy, A., and Hutter, M.
\newblock On the role of neural collapse in transfer learning.
\newblock In \emph{International Conference on Learning Representations}, 2022.

\bibitem[Han et~al.(2026)Han, Wang, Wang, Hu, Fu, and Jin]{han2026gfmuc}
Han, R., Wang, X., Wang, L., Hu, D., Fu, R., and Jin, D.
\newblock A graph foundation model for unified clustering.
\newblock In \emph{Advances in Neural Information Processing Systems}, 2026.
\newblock URL \url{https://neurips.cc/virtual/2026/poster/154668}.

\bibitem[Hsu et~al.(2025)Hsu, Liu, Zhao, and Li]{hsu2025tsa}
Hsu, H. H.-H., Liu, S., Zhao, H., and Li, P.
\newblock Structural alignment improves graph test-time adaptation.
\newblock \emph{arXiv preprint arXiv:2502.18334}, 2025.

\bibitem[Hu et~al.(2020)Hu, Fey, Zitnik, Dong, Ren, Liu, Catasta, and
  Leskovec]{hu2020ogb}
Hu, W., Fey, M., Zitnik, M., Dong, Y., Ren, H., Liu, B., Catasta, M., and
  Leskovec, J.
\newblock Open graph benchmark: Datasets for machine learning on graphs.
\newblock In \emph{Advances in Neural Information Processing Systems},
  volume~33, 2020.

\bibitem[Huang et~al.(2021)Huang, He, Singh, Lim, and Benson]{huang2021cs}
Huang, Q., He, H., Singh, A., Lim, S.-N., and Benson, A.~R.
\newblock Combining label propagation and simple models out-performs graph
  neural networks.
\newblock In \emph{International Conference on Learning Representations}, 2021.
\newblock arXiv:2010.13993.

\bibitem[Huh et~al.(2024)Huh, Cheung, Wang, and Isola]{huh2024platonic}
Huh, M., Cheung, B., Wang, T., and Isola, P.
\newblock Position: The {P}latonic representation hypothesis.
\newblock In \emph{Proceedings of the 41st International Conference on Machine
  Learning}, volume 235 of \emph{Proceedings of Machine Learning Research},
  pp.\  20617--20642, 2024.

\bibitem[Khatir et~al.(2024)Khatir, Kabra, and Reddy]{khatir2024aligned}
Khatir, M., Kabra, S., and Reddy, C.~K.
\newblock Aligned at the start: Conceptual groupings in {LLM} embeddings.
\newblock \emph{arXiv preprint arXiv:2406.05315}, 2024.

\bibitem[Khosla et~al.(2020)Khosla, Teterwak, Wang, Sarna, Tian, Isola,
  Maschinot, Liu, and Krishnan]{khosla2020supcon}
Khosla, P., Teterwak, P., Wang, C., Sarna, A., Tian, Y., Isola, P., Maschinot,
  A., Liu, C., and Krishnan, D.
\newblock Supervised contrastive learning.
\newblock In \emph{Advances in Neural Information Processing Systems}, 2020.

\bibitem[Kipf \& Welling(2017)Kipf and Welling]{kipf2017gcn}
Kipf, T.~N. and Welling, M.
\newblock Semi-supervised classification with graph convolutional networks.
\newblock In \emph{International Conference on Learning Representations}, 2017.

\bibitem[Li et~al.(2025{\natexlab{a}})Li, Su, Liu, Zhang, Li, Zhou, Li, and
  Wang]{li2025twofacets}
Li, X., Su, D., Liu, S., Zhang, R., Li, Z., Zhou, B., Li, R.-H., and Wang, G.
\newblock Two facets of the same optimization coin: Model degradation and
  representation collapse in graph foundation models.
\newblock \emph{arXiv preprint arXiv:2509.08401}, 2025{\natexlab{a}}.

\bibitem[Li et~al.(2025{\natexlab{b}})Li, Michaud, Baek, Engels, Sun, and
  Tegmark]{li2025geometry}
Li, Y., Michaud, E.~J., Baek, D.~D., Engels, J., Sun, X., and Tegmark, M.
\newblock The geometry of concepts: Sparse autoencoder feature structure.
\newblock \emph{Entropy}, 27\penalty0 (4):\penalty0 344, 2025{\natexlab{b}}.
\newblock \doi{10.3390/e27040344}.

\bibitem[Lipton et~al.(2018)Lipton, Wang, and Smola]{lipton2018bbse}
Lipton, Z.~C., Wang, Y.-X., and Smola, A.~J.
\newblock Detecting and correcting for label shift with black box predictors.
\newblock In \emph{International Conference on Machine Learning}, 2018.
\newblock arXiv:1802.03916.

\bibitem[Liu et~al.(2024{\natexlab{a}})Liu, Feng, Kong, Liang, Tao, Chen, and
  Zhang]{liu2024ofa}
Liu, H., Feng, J., Kong, L., Liang, N., Tao, D., Chen, Y., and Zhang, M.
\newblock One for all: Towards training one graph model for all classification
  tasks.
\newblock In \emph{International Conference on Learning Representations},
  2024{\natexlab{a}}.

\bibitem[Liu et~al.(2024{\natexlab{b}})Liu, Zou, Zhao, and
  Li]{liu2024pairalign}
Liu, S., Zou, D., Zhao, H., and Li, P.
\newblock Pairwise alignment improves graph domain adaptation.
\newblock In \emph{Proceedings of the 41st International Conference on Machine
  Learning}, volume 235 of \emph{Proceedings of Machine Learning Research},
  pp.\  32552--32575, 2024{\natexlab{b}}.

\bibitem[Liu et~al.(2019)Liu, Lee, Park, Kim, Yang, Hwang, and
  Yang]{liu2019tpn}
Liu, Y., Lee, J., Park, M., Kim, S., Yang, E., Hwang, S.~J., and Yang, Y.
\newblock Learning to propagate labels: Transductive propagation network for
  few-shot learning.
\newblock In \emph{International Conference on Learning Representations}, 2019.
\newblock arXiv:1805.10002.

\bibitem[Ma et~al.(2025)Ma, Wang, Wang, Zou, and Zhang]{ma2025gilt}
Ma, W., Wang, Y., Wang, X., Zou, L., and Zhang, M.
\newblock {GILT}: An {LLM}-free, tuning-free graph foundational model for
  in-context learning.
\newblock \emph{arXiv preprint arXiv:2510.04567}, 2025.

\bibitem[Mao et~al.(2024)Mao, Chen, Tang, Zhao, Ma, Zhao, Shah, Galkin, and
  Tang]{mao2024position}
Mao, H., Chen, Z., Tang, W., Zhao, J., Ma, Y., Zhao, T., Shah, N., Galkin, M.,
  and Tang, J.
\newblock Position: Graph foundation models are already here.
\newblock In \emph{Proceedings of the 41st International Conference on Machine
  Learning}, volume 235 of \emph{Proceedings of Machine Learning Research},
  pp.\  34670--34692, 2024.

\bibitem[Mernyei \& Cangea(2020)Mernyei and Cangea]{mernyei2020wikics}
Mernyei, P. and Cangea, C.
\newblock {Wiki-CS}: A {W}ikipedia-based benchmark for graph neural networks.
\newblock \emph{arXiv preprint arXiv:2007.02901}, 2020.

\bibitem[P{\'a}ndy et~al.(2022)P{\'a}ndy, Agostinelli, Uijlings, Ferrari, and
  Mensink]{pandy2022gbc}
P{\'a}ndy, M., Agostinelli, A., Uijlings, J., Ferrari, V., and Mensink, T.
\newblock Transferability estimation using {B}hattacharyya class separability.
\newblock In \emph{IEEE/CVF Conference on Computer Vision and Pattern
  Recognition}, pp.\  9162--9172, 2022.
\newblock \doi{10.1109/cvpr52688.2022.00896}.

\bibitem[Papyan et~al.(2020)Papyan, Han, and Donoho]{papyan2020neuralcollapse}
Papyan, V., Han, X.~Y., and Donoho, D.~L.
\newblock Prevalence of neural collapse during the terminal phase of deep
  learning training.
\newblock \emph{Proceedings of the National Academy of Sciences}, 117\penalty0
  (40):\penalty0 24652--24663, 2020.
\newblock \doi{10.1073/pnas.2015509117}.

\bibitem[Park et~al.(2025)Park, Choe, Jiang, and Veitch]{park2025geometry}
Park, K., Choe, Y.~J., Jiang, Y., and Veitch, V.
\newblock The geometry of categorical and hierarchical concepts in large
  language models.
\newblock In \emph{International Conference on Learning Representations}, 2025.

\bibitem[Pei et~al.(2020)Pei, Wei, Chang, Lei, and Yang]{pei2020geomgcn}
Pei, H., Wei, B., Chang, K. C.-C., Lei, Y., and Yang, B.
\newblock {Geom-GCN}: Geometric graph convolutional networks.
\newblock In \emph{International Conference on Learning Representations}, 2020.

\bibitem[Rigollet(2007)]{rigollet2007cluster}
Rigollet, P.
\newblock Generalization error bounds in semi-supervised classification under
  the cluster assumption.
\newblock \emph{Journal of Machine Learning Research}, 8:\penalty0 1369--1392,
  2007.

\bibitem[Saerens et~al.(2002)Saerens, Latinne, and
  Decaestecker]{saerens2002adjusting}
Saerens, M., Latinne, P., and Decaestecker, C.
\newblock Adjusting the outputs of a classifier to new a priori probabilities:
  A simple procedure.
\newblock \emph{Neural Computation}, 14\penalty0 (1):\penalty0 21--41, 2002.
\newblock \doi{10.1162/089976602753284446}.

\bibitem[Sakata et~al.(2025)Sakata, Heinzerling, Yokoi, Ito, and
  Inui]{sakata2025entity}
Sakata, M., Heinzerling, B., Yokoi, S., Ito, T., and Inui, K.
\newblock On entity identification in language models.
\newblock In \emph{Findings of the Association for Computational Linguistics:
  ACL 2025}, pp.\  16717--16741, 2025.
\newblock \doi{10.18653/v1/2025.findings-acl.858}.

\bibitem[Sakata et~al.(2026)Sakata, Ito, Yokoi, Inui, and
  Heinzerling]{sakata2026hierarchical}
Sakata, M., Ito, T., Yokoi, S., Inui, K., and Heinzerling, B.
\newblock Linear representations of hierarchical concepts in language models.
\newblock \emph{arXiv preprint arXiv:2604.07886}, 2026.

\bibitem[Shchur et~al.(2018)Shchur, Mumme, Bojchevski, and
  G{\"u}nnemann]{shchur2018pitfalls}
Shchur, O., Mumme, M., Bojchevski, A., and G{\"u}nnemann, S.
\newblock Pitfalls of graph neural network evaluation.
\newblock \emph{arXiv preprint arXiv:1811.05868}, 2018.

\bibitem[Snell et~al.(2017)Snell, Swersky, and Zemel]{snell2017protonet}
Snell, J., Swersky, K., and Zemel, R.
\newblock Prototypical networks for few-shot learning.
\newblock In \emph{Advances in Neural Information Processing Systems}, 2017.

\bibitem[Sun et~al.(2022)Sun, Murphy, Ebrahimi, and D'Amour]{sun2022ttlsa}
Sun, Q., Murphy, K., Ebrahimi, S., and D'Amour, A.
\newblock Beyond invariance: Test-time label-shift adaptation for distributions
  with ``spurious'' correlations.
\newblock \emph{arXiv preprint arXiv:2211.15646}, 2022.

\bibitem[van~den Oord et~al.(2017)van~den Oord, Vinyals, and
  Kavukcuoglu]{oord2017vqvae}
van~den Oord, A., Vinyals, O., and Kavukcuoglu, K.
\newblock Neural discrete representation learning.
\newblock In \emph{Advances in Neural Information Processing Systems}, 2017.

\bibitem[van~den Oord et~al.(2018)van~den Oord, Li, and Vinyals]{oord2018cpc}
van~den Oord, A., Li, Y., and Vinyals, O.
\newblock Representation learning with contrastive predictive coding.
\newblock \emph{arXiv preprint arXiv:1807.03748}, 2018.

\bibitem[Wang et~al.(2025{\natexlab{a}})Wang, Fan, Wang, and
  Ma]{wang2025transferability}
Wang, Y., Fan, W., Wang, S., and Ma, Y.
\newblock Towards graph foundation models: A transferability perspective.
\newblock \emph{arXiv preprint arXiv:2503.09363}, 2025{\natexlab{a}}.

\bibitem[Wang et~al.(2023)Wang, Luo, Zheng, Huang, and
  Baktashmotlagh]{wang2023ncti}
Wang, Z., Luo, Y., Zheng, L., Huang, Z., and Baktashmotlagh, M.
\newblock How far pre-trained models are from neural collapse on the target
  dataset informs their transferability.
\newblock In \emph{IEEE/CVF International Conference on Computer Vision}, pp.\
  5526--5535, 2023.
\newblock \doi{10.1109/iccv51070.2023.00511}.

\bibitem[Wang et~al.(2024)Wang, Zhang, Chawla, Zhang, and Ye]{wang2024gft}
Wang, Z., Zhang, Z., Chawla, N.~V., Zhang, C., and Ye, Y.
\newblock {GFT}: Graph foundation model with transferable tree vocabulary.
\newblock In \emph{Advances in Neural Information Processing Systems}, 2024.

\bibitem[Wang et~al.(2025{\natexlab{b}})Wang, Liu, Ma, Li, Zhang, Fu, Li, Yuan,
  Song, Ma, Zeng, Chen, Zhao, Li, Jiang, Lio, Chawla, Zhang, and
  Ye]{wang2025survey}
Wang, Z., Liu, Z., Ma, T., Li, J., Zhang, Z., Fu, X., Li, Y., Yuan, Z., Song,
  W., Ma, Y., Zeng, Q., Chen, X., Zhao, J., Li, J., Jiang, M., Lio, P., Chawla,
  N., Zhang, C., and Ye, Y.
\newblock Graph foundation models: A comprehensive survey.
\newblock \emph{arXiv preprint arXiv:2505.15116}, 2025{\natexlab{b}}.

\bibitem[Westerhoff et~al.(2025)Westerhoff, Atefi, Koddenbrock, Figueroa,
  L{\"o}ser, Rodner, and Gers]{westerhoff2025imprint}
Westerhoff, J., Atefi, G., Koddenbrock, M., Figueroa, A., L{\"o}ser, A.,
  Rodner, E., and Gers, F.~A.
\newblock Robust weight imprinting: Insights from neural collapse and
  proxy-based aggregation.
\newblock \emph{Transactions on Machine Learning Research}, 2025.

\bibitem[Wu et~al.(2019)Wu, Souza, Zhang, Fifty, Yu, and Weinberger]{wu2019sgc}
Wu, F., Souza, A., Zhang, T., Fifty, C., Yu, T., and Weinberger, K.
\newblock Simplifying graph convolutional networks.
\newblock In \emph{Proceedings of the 36th International Conference on Machine
  Learning}, volume~97 of \emph{Proceedings of Machine Learning Research}, pp.\
   6861--6871, 2019.

\bibitem[Xia \& Huang(2024)Xia and Huang]{xia2024anygraph}
Xia, L. and Huang, C.
\newblock {AnyGraph}: Graph foundation model in the wild.
\newblock \emph{arXiv preprint arXiv:2408.10700}, 2024.

\bibitem[Yang et~al.(2016)Yang, Cohen, and Salakhutdinov]{yang2016planetoid}
Yang, Z., Cohen, W.~W., and Salakhutdinov, R.
\newblock Revisiting semi-supervised learning with graph embeddings.
\newblock In \emph{Proceedings of the 33rd International Conference on Machine
  Learning}, volume~48 of \emph{Proceedings of Machine Learning Research}, pp.\
   40--48, 2016.

\bibitem[You et~al.(2021)You, Liu, Wang, and Long]{you2021logme}
You, K., Liu, Y., Wang, J., and Long, M.
\newblock {LogME}: Practical assessment of pre-trained models for transfer
  learning.
\newblock In \emph{Proceedings of the 38th International Conference on Machine
  Learning}, volume 139 of \emph{Proceedings of Machine Learning Research},
  pp.\  12133--12143, 2021.

\bibitem[Yu et~al.(2026)Yu, Ye, Liang, Zhou, Cheng, Zhang, and
  Fang]{yu2026evaluating}
Yu, X., Ye, S., Liang, R., Zhou, C., Cheng, H., Zhang, X., and Fang, Y.
\newblock Evaluating progress in graph foundation models: A comprehensive
  benchmark and new insights.
\newblock \emph{arXiv preprint arXiv:2603.10033}, 2026.

\bibitem[Zeng et~al.(2020)Zeng, Zhou, Srivastava, Kannan, and
  Prasanna]{zeng2020graphsaint}
Zeng, H., Zhou, H., Srivastava, A., Kannan, R., and Prasanna, V.
\newblock {GraphSAINT}: Graph sampling based inductive learning method.
\newblock In \emph{International Conference on Learning Representations}, 2020.

\bibitem[Zhai et~al.(2026)Zhai, Li, Tan, Wang, and Zhang]{zhai2026rgvq}
Zhai, Z., Li, F., Tan, X., Wang, X., and Zhang, W.
\newblock Graph is a natural regularization: Revisiting vector quantization for
  graph representation learning.
\newblock In \emph{International Conference on Machine Learning}, 2026.
\newblock arXiv:2508.06588.

\bibitem[Zhao et~al.(2024)Zhao, Chen, Sun, Cheng, and Li]{zhao2024gcope}
Zhao, H., Chen, A., Sun, X., Cheng, H., and Li, J.
\newblock All in one and one for all: A simple yet effective method towards
  cross-domain graph pretraining.
\newblock In \emph{Proceedings of the 30th ACM SIGKDD Conference on Knowledge
  Discovery and Data Mining}, pp.\  4443--4454, 2024.
\newblock \doi{10.1145/3637528.3671913}.

\bibitem[Zhao et~al.(2025)Zhao, Zhu, Galkin, Mostafa, Bronstein, and
  Tang]{zhao2025graphany}
Zhao, J., Zhu, Z., Galkin, M., Mostafa, H., Bronstein, M., and Tang, J.
\newblock Fully-inductive node classification on arbitrary graphs.
\newblock In \emph{International Conference on Learning Representations}, 2025.

\bibitem[Zhou et~al.(2003)Zhou, Bousquet, Lal, Weston, and
  Sch{\"o}lkopf]{zhou2003consistency}
Zhou, D., Bousquet, O., Lal, T.~N., Weston, J., and Sch{\"o}lkopf, B.
\newblock Learning with local and global consistency.
\newblock In \emph{Advances in Neural Information Processing Systems 16}, 2003.

\end{thebibliography}
\bibliographystyle{icml2027}

\newpage
\appendix
\onecolumn
\section{Proofs}
\label{app:proofs}

\paragraph{Theorem~\ref{thm:fewshot}.}
Put $\mu_a=0$ without loss of generality and write $u=x-\mu_a\sim\mathcal{N}(0,\Sigma)$, $e_a=\hat\mu_a-\mu_a$ and $e_b=\hat\mu_b-\mu_b$, both $\mathcal{N}(0,\Sigma/k)$, with $u,e_a,e_b$ independent. The query is misassigned when
\[
D=\lVert x-\hat\mu_b\rVert^2-\lVert x-\hat\mu_a\rVert^2=\lVert\delta\rVert^2+2u^\top\delta-2\delta^\top e_b+\lVert e_b\rVert^2-\lVert e_a\rVert^2+2u^\top(e_a-e_b)
\]
is at most zero. $\mathbb{E}D=\lVert\delta\rVert^2$, since $\mathbb{E}\lVert e_a\rVert^2=\mathbb{E}\lVert e_b\rVert^2$. Each cross moment of the five random terms contains an odd power of a zero-mean Gaussian vector that is independent of the remaining factors, so the terms are uncorrelated. Their variances are $4\delta^\top\Sigma\delta$, $4\delta^\top\Sigma\delta/k$, $4\operatorname{tr}(\Sigma^2)/k^2$ (each squared norm has variance $2\operatorname{tr}(\Sigma^2)/k^2$) and $\mathbb{E}[4(e_a-e_b)^\top uu^\top(e_a-e_b)]=8\operatorname{tr}(\Sigma^2)/k$. Hence $\operatorname{Var}D=V$. Cantelli's inequality gives $P(D\le 0)\le V/(V+(\mathbb{E}D)^2)$. The $C$-class statement follows from the union bound. \hfill$\square$

\paragraph{Proposition~\ref{prop:bayes}.}
$P(y\mid s,c)\propto P(s\mid y,c)P(y\mid c)=P(s\mid y)\pi_c(y)\propto p(y)\pi_c(y)/\rho(y)$, using A and then B. \hfill$\square$

\paragraph{A coupling lemma.}
For joint laws $P=P_sP_{y|s}$ and $Q=Q_sQ_{y|s}$ of $(s,y)$,
$\mathbb{E}_{s\sim P_s}\mathrm{TV}(P_{y|s},Q_{y|s})=\mathrm{TV}(P_sP_{y|s},P_sQ_{y|s})\le\mathrm{TV}(P,Q)+\mathrm{TV}(Q_sQ_{y|s},P_sQ_{y|s})\le 2\,\mathrm{TV}(P,Q)$,
because $\mathrm{TV}(Q_sQ_{y|s},P_sQ_{y|s})=\mathrm{TV}(Q_s,P_s)\le\mathrm{TV}(P,Q)$.

\paragraph{Theorem~\ref{thm:prior}.}
(a) $\arg\max q_i$ is the Bayes rule given $(s_i,c_i)$ by Proposition~\ref{prop:bayes}. Both $\arg\max p_i$, a function of $s_i$, and the majority class of the cluster, a function of $c_i$, are decision rules given $(s_i,c_i)$, and the accuracy of the latter is $\mathrm{Pur}$. No such rule beats the Bayes rule.
(c) The same argument, since the coarser cluster is a function of the finer one.
(b) Fix a cluster $c$ and let $P_c$ be the law of $(s,y)$ in it, $\pi_c(y)P(s\mid y)$, and $P'_c$ the law with prior $\pi$ and the same $P(s\mid y)$. With $\rho=\pi$ the posterior of $P'_c$ given $s$ is $p$. At each node, using $p(\hat y^{R})\le p(\hat y^{B})$ for the refined and base predictions,
$q(\hat y^{R})-q(\hat y^{B})\le[q(\hat y^{R})-p(\hat y^{R})]+[p(\hat y^{B})-q(\hat y^{B})]\le 2\,\mathrm{TV}(q,p)$.
By the lemma, the expected value over the cluster is at most $4\,\mathrm{TV}(P_c,P'_c)=4\,\mathrm{TV}(\pi_c,\pi)$, as the two laws share $P(s\mid y)$. Averaging over clusters gives (b). If $\rho\neq\pi$, (a) and (c) are unchanged and (b) holds with the base rule taken as $\arg\max p_i\pi/\rho$. \hfill$\square$

\paragraph{Proposition~\ref{prop:estimate}.}
$\hat q$ is the posterior given $s$ of the law $\hat\pi_c(y)P(s\mid y)$, which is at total variation $\mathrm{TV}(\hat\pi_c,\pi_c)$ from the true law of cluster $c$. The argument of (b), with $\hat q$ in place of $p$ and the Bayes rule in place of the base rule, gives the bound. Theorem~\ref{thm:prior}(b) is the case $\hat\pi_c=\pi$. \hfill$\square$

\section{Monte Carlo Check of the Bounds}
\label{app:check}
\begin{table}[h]
\caption{Monte Carlo check of the bounds (\texttt{scripts/check\_theory.py}). Top: Theorem~\ref{thm:fewshot}, two Gaussian classes with a random anisotropic covariance, $2\times10^5$ queries. Bottom: Theorem~\ref{thm:prior} and Proposition~\ref{prop:estimate}, 4 classes, 40 clusters whose priors are drawn from a Dirichlet distribution (small concentration: purer clusters; $10^6$: priors equal to the graph's), $2\times10^5$ nodes, and a calibrated base posterior. EM uses $m$ nodes per cluster.}
\label{tab:theorycheck}
\centering\small
\begin{tabular}{rrrrrrr}
\toprule
$d$ & $k$ & $\lVert\delta\rVert$ & error & bound & $\mathrm{Var}\,D$ (sim.) & $V$ \\
\midrule
16 & 1 & 2.0 & 0.4274 & 0.9707 & 531.9 & 530.5 \\
16 & 5 & 2.0 & 0.3245 & 0.8442 & 87.1 & 86.7 \\
64 & 1 & 3.0 & 0.3947 & 0.9358 & 1178.7 & 1181.4 \\
64 & 3 & 3.0 & 0.3221 & 0.8305 & 393.8 & 396.8 \\
64 & 5 & 1.5 & 0.4250 & 0.9660 & 144.1 & 143.9 \\
8 & 1 & 1.0 & 0.4528 & 0.9869 & 75.1 & 75.2 \\
\midrule
concentration & base & refined & purity & gain & $4\,\mathrm{Dep}$ & EM loss / bound, $m=5,20,100$ \\
\midrule
0.2 & 0.5474 & 0.8438 & 0.7647 & 0.2964 & 2.2372 & 0.162/1.46, 0.082/0.94, 0.018/0.48 \\
1 & 0.5158 & 0.6735 & 0.5268 & 0.1577 & 1.2691 & 0.161/1.16, 0.151/1.08, 0.095/0.80 \\
5 & 0.5674 & 0.6231 & 0.3731 & 0.0556 & 0.5950 & 0.099/1.03, 0.099/0.89, 0.060/0.61 \\
$10^6$ & 0.6449 & 0.6446 & 0.2576 & -0.0003 & 0.0394 & 0.041/0.89, 0.033/0.78, 0.020/0.52 \\
\bottomrule
\end{tabular}
\end{table}

\section{Hyperparameters}
\label{app:hp}
All pretraining objectives use Adam with learning rate $10^{-3}$, 1000 steps, batches of 256 nodes (or the whole graph if it is smaller), feature dropout 0.2, Gaussian noise with standard deviation 0.1, and a neighbor as the second view with probability 0.5. The temperature is 0.2 for InfoNCE and SupCon. \clustergfm{} uses $\lambda=1$ unless stated, $K=64$ prototypes, Sinkhorn regularization 0.05 with three iterations, and prototype temperature 0.1. VQ uses a commitment weight of 0.25. The GCN baseline has 64 hidden units, dropout 0.5, learning rate 0.01 and weight decay $5\times10^{-4}$. Logistic regression uses standardized inputs and $C=1$. NMI, silhouette and the NC1 ratio are computed on at most 4000 randomly chosen nodes per graph.

CPI uses the registered setting $T=2$, $m=64$ nodes per cluster (at most 4096 clusters, which binds only on ogbn-products), $\alpha=10$, $J=5$ $k$-means starts of 25 Lloyd iterations each, 10 EM steps, and a Dirichlet prior centred on the uniform distribution. Label propagation uses the symmetric normalized adjacency with self-loops, 10 steps, and the support nodes clamped.

\section{Datasets}
\begin{table}[h]
\caption{The 12 small graphs. Homophily is the fraction of edges that join nodes of the same class. All are pretraining sources and held-out targets. Flickr (89{,}250 nodes), ogbn-arxiv (169{,}343), Reddit2 (232{,}965) and ogbn-products (2{,}449{,}029) are used only as targets.}
\label{tab:data}
\centering\small
\begin{tabular}{lrrrrrr}
\toprule
Graph & Nodes & Edges & Features & Classes & Homophily & Mean degree \\
\midrule
Cora & 2{,}708 & 5{,}278 & 1{,}433 & 7 & 0.81 & 3.9 \\
CiteSeer & 3{,}327 & 4{,}552 & 3{,}703 & 6 & 0.74 & 2.7 \\
PubMed & 19{,}717 & 44{,}324 & 500 & 3 & 0.80 & 4.5 \\
Photo & 7{,}650 & 119{,}081 & 745 & 8 & 0.83 & 31.1 \\
Computers & 13{,}752 & 245{,}861 & 767 & 10 & 0.78 & 35.8 \\
Coauthor CS & 18{,}333 & 81{,}894 & 6{,}805 & 15 & 0.81 & 8.9 \\
Coauthor Physics & 34{,}493 & 247{,}962 & 8{,}415 & 5 & 0.93 & 14.4 \\
Wiki-CS & 11{,}701 & 215{,}603 & 300 & 10 & 0.65 & 36.9 \\
Cornell & 183 & 277 & 1{,}703 & 5 & 0.12 & 3.0 \\
Texas & 183 & 279 & 1{,}703 & 5 & 0.06 & 3.0 \\
Wisconsin & 251 & 450 & 1{,}703 & 5 & 0.18 & 3.6 \\
Actor & 7{,}600 & 26{,}659 & 932 & 5 & 0.22 & 7.0 \\
\bottomrule
\end{tabular}

\end{table}

\section{Published Models and the Raw Inputs}
\label{app:bench}
\Cref{tab:bench} compares \clustergfm{} with three published GFMs that predict labels on a new graph without a gradient step on it, on the draws of the main experiments. GraphPFN 1.3 \citep{eremeev2026graphpfn} is run in its in-context mode with the inputs that suited it best on draws not used here; GILT \citep{ma2025gilt} is not scored on the graphs it was trained on. GraphAny has the highest mean over the 12 small graphs. \Cref{tab:benchtests} gives the tests. An earlier version of the cluster step, which adds the cluster mean of standardized scores to each node, raised GraphAny by 1.0 point over the 12 small graphs ($p=0.034$), GraphPFN by 0.8 ($p=0.13$) and GILT by 0.5 ($p=0.11$, 7 graphs); with nodes shuffled between clusters it lowered all three.

\begin{table*}[h]
\caption{Few-shot accuracy (\%), mean over $k\in\{1,3,5\}$ and draws 100--119 (100--109 on the four large graphs). ``Seen'': the graph is in GILT's training set. Bold: best per graph.}
\label{tab:bench}
\centering\small
\begin{tabular}{lrrrrrrrr}
\toprule
 & & \multicolumn{2}{c}{Trained on target} & \multicolumn{3}{c}{Published GFMs} & \multicolumn{2}{c}{Ours} \\
\cmidrule(lr){3-4}\cmidrule(lr){5-7}\cmidrule(lr){8-9}
Graph & Raw inputs & SGC & GCN & GraphAny & GILT & GraphPFN & ClusterGFM & + inputs \\
\midrule
Cora & 54.8 & 47.3 & 53.0 & 55.5 & \textbf{63.2} & 48.3 & 45.4 & 53.5 \\
CiteSeer & 51.4 & 40.3 & 41.9 & 46.1 & \textbf{52.4} & 41.6 & 35.2 & 46.3 \\
PubMed & \textbf{60.8} & 49.1 & 57.8 & 58.0 & 60.2 & 49.2 & 48.4 & 57.8 \\
Photo & 69.3 & 68.8 & 52.1 & \textbf{76.0} & seen & 69.0 & \textbf{76.0} & 74.9 \\
Computers & 54.7 & 56.9 & 33.4 & \textbf{64.3} & seen & 58.3 & 59.9 & 60.1 \\
Coauthor CS & \textbf{83.9} & 64.2 & 78.9 & 77.9 & seen & 73.3 & 69.3 & 80.9 \\
Coauthor Physics & 78.1 & 57.7 & \textbf{81.1} & 79.3 & seen & 68.2 & 60.5 & 74.4 \\
Wiki-CS & 47.4 & 46.6 & 34.9 & 52.9 & \textbf{55.0} & 46.1 & 51.7 & 51.3 \\
Cornell & \textbf{45.7} & 40.4 & 36.2 & 43.1 & 26.6 & 36.7 & 29.7 & 39.2 \\
Texas & 49.4 & 47.5 & 40.1 & \textbf{58.4} & 37.0 & 42.1 & 31.0 & 42.2 \\
Wisconsin & 49.0 & 43.6 & 37.4 & \textbf{50.9} & 30.8 & 36.6 & 29.1 & 41.5 \\
Actor & 21.5 & \textbf{22.0} & 21.7 & 20.0 & seen & 21.0 & 21.2 & 21.5 \\
\midrule
Mean of 12 & 55.5 & 48.7 & 47.4 & 56.9 & -- & 49.2 & 46.4 & 53.6 \\
Mean of 7 new to GILT & 51.2 & 45.0 & 43.0 & 52.1 & 46.5 & 42.9 & 38.6 & 47.4 \\
\midrule
Flickr & 18.9 & 16.6 & 15.5 & 16.3 & seen & \textbf{19.1} & 18.0 & 18.8 \\
ogbn-arxiv & 28.8 & 25.7 & 19.6 & 20.2 & seen & 22.1 & 28.7 & \textbf{30.8} \\
Reddit2 & 54.1 & 69.4 & 46.4 & 81.9 & \textbf{85.6} & 63.6 & 79.0 & 72.2 \\
ogbn-products & 26.3 & 21.1 & 8.4 & 19.8 & \textbf{35.5} & OOM & 20.8 & 25.6 \\
\bottomrule
\end{tabular}

\end{table*}

\begin{table}[h]
\caption{\clustergfm{} and \clustergfm{} joined to its inputs against each published model, over the small graphs where that model may be tested. Holm-corrected over the six comparisons.}
\label{tab:benchtests}
\centering\small\setlength{\tabcolsep}{3pt}
\begin{tabular}{llrrrr}
\toprule
Method & Compared with & Diff. & 95\% CI & $p_{\mathrm{Holm}}$ & Wins \\
\midrule
ClusterGFM & GraphPFN & $-2.8$ & $[-5.8, +0.4]$ & 0.259 & 4/12 \\
ClusterGFM & GILT & $-7.8$ & $[-13.4, -2.5]$ & 0.188 & 1/7 \\
ClusterGFM & GraphAny & $-10.4$ & $[-15.4, -5.8]$ & 0.017 & 2/12 \\
ClusterGFM + inputs & GraphPFN & $+4.4$ & $[+2.9, +5.8]$ & 0.003 & 12/12 \\
ClusterGFM + inputs & GILT & $+0.9$ & $[-4.7, +6.8]$ & 0.812 & 3/7 \\
ClusterGFM + inputs & GraphAny & $-3.2$ & $[-6.4, -0.7]$ & 0.188 & 3/12 \\
\bottomrule
\end{tabular}

\end{table}

\section{Dose-Response, by Graph}
\begin{table*}[h]
\caption{Few-shot accuracy (\%) of encoders pretrained with prototype weight $\lambda$ (``no InfoNCE'': the prototype term alone), mean over 10 pretraining seeds, draws 100--119 and $k\in\{1,3,5\}$. ``Raw'': the prototype classifier on the inputs.}
\label{tab:dose}
\centering\small
\begin{tabular}{lrrrrrrrrrrr}
\toprule
Graph & $\lambda{=}0$ & 0.25 & 0.5 & 1 & 2 & 4 & 8 & 16 & 32 & no InfoNCE & Raw \\
\midrule
Cora & 44.2 & 44.7 & 45.0 & 45.4 & 46.2 & 46.9 & 47.1 & 46.7 & 46.4 & 45.8 & 54.8 \\
CiteSeer & 32.9 & 33.6 & 34.1 & 35.2 & 36.6 & 38.7 & 40.4 & 41.9 & 42.5 & 42.8 & 51.4 \\
PubMed & 46.2 & 46.9 & 47.4 & 48.4 & 50.0 & 51.8 & 53.9 & 54.9 & 55.9 & 56.4 & 60.8 \\
Photo & 76.0 & 76.0 & 76.0 & 76.0 & 75.7 & 75.6 & 75.2 & 74.5 & 74.4 & 74.0 & 69.3 \\
Computers & 59.5 & 59.6 & 59.8 & 59.9 & 60.2 & 60.1 & 59.5 & 58.9 & 59.0 & 58.3 & 54.7 \\
Coauthor CS & 67.2 & 67.6 & 68.2 & 69.3 & 71.2 & 72.8 & 74.5 & 75.5 & 75.8 & 76.6 & 83.9 \\
Coauthor Physics & 58.3 & 59.2 & 59.6 & 60.5 & 61.8 & 63.1 & 65.3 & 66.5 & 67.2 & 68.0 & 78.1 \\
Wiki-CS & 51.4 & 51.6 & 51.6 & 51.7 & 51.7 & 51.1 & 50.5 & 50.1 & 49.7 & 49.2 & 47.4 \\
Cornell & 27.8 & 28.2 & 28.7 & 29.7 & 30.4 & 32.1 & 33.4 & 33.9 & 35.0 & 35.4 & 45.7 \\
Texas & 29.7 & 30.0 & 30.1 & 31.0 & 31.2 & 32.9 & 33.6 & 34.6 & 35.8 & 36.4 & 49.4 \\
Wisconsin & 27.4 & 27.8 & 28.2 & 29.1 & 29.7 & 30.8 & 31.9 & 32.7 & 33.0 & 33.6 & 49.0 \\
Actor & 21.2 & 21.2 & 21.2 & 21.2 & 21.1 & 21.1 & 21.0 & 21.1 & 21.0 & 21.1 & 21.5 \\
\midrule
Mean & 45.1 & 45.5 & 45.8 & 46.4 & 47.1 & 48.1 & 48.9 & 49.3 & 49.6 & 49.8 & 55.5 \\
\bottomrule
\end{tabular}

\end{table*}

\section{Design Grid of CPI}
\label{app:grid}
The grid crossed $T\in\{0.5,1,2\}$, $m\in\{8,16,32,64,128\}$, $\alpha\in\{0,3,10,30\}$, $J\in\{1,5\}$, 1 or 10 EM steps, and a Dirichlet prior centred on the uniform prior or on the graph-wide EM estimate: 480 settings, plus the reference steps of \cref{tab:grid}. All were scored on draws 0--9 of the 12 small graphs. The registered rule picks the best mean over the five base models. Centring on the uniform prior was better on average than centring on the graph-wide estimate ($+1.30$ against $+0.27$ points, averaged over the rest of the grid), and the graph-wide prior on its own was harmful. Both observations were written down before the test split was scored.

\begin{table}[h]
\caption{Gain over the base model (points) on the development split, mean over the 12 small graphs: the eight best CPI settings, then the reference steps.}
\label{tab:grid}
\centering\scriptsize\setlength{\tabcolsep}{3pt}
\begin{tabular}{lrrrrrr}
\toprule
Step (dev split) & GraphAny & Raw & ClusterGFM & SGC & GCN & Mean \\
\midrule
CPI: $T{=}2$, $m{=}64$, $\alpha{=}10$, $J{=}5$, 10 steps, uniform centre & $+1.4$ & $+1.6$ & $+4.5$ & $+3.7$ & $+0.4$ & $+2.3$ \\
CPI: $T{=}2$, $m{=}64$, $\alpha{=}30$, $J{=}5$, 10 steps, uniform centre & $+1.7$ & $+1.7$ & $+3.8$ & $+3.6$ & $+0.7$ & $+2.3$ \\
CPI: $T{=}2$, $m{=}64$, $\alpha{=}3$, $J{=}5$, 10 steps, uniform centre & $+1.2$ & $+1.5$ & $+4.8$ & $+3.7$ & $+0.2$ & $+2.3$ \\
CPI: $T{=}1$, $m{=}64$, $\alpha{=}3$, $J{=}5$, 10 steps, uniform centre & $+1.6$ & $+1.6$ & $+3.9$ & $+3.6$ & $+0.3$ & $+2.2$ \\
CPI: $T{=}2$, $m{=}64$, $\alpha{=}0$, $J{=}5$, 10 steps, uniform centre & $+1.0$ & $+1.2$ & $+4.9$ & $+3.6$ & $+0.1$ & $+2.2$ \\
CPI: $T{=}2$, $m{=}128$, $\alpha{=}30$, $J{=}5$, 10 steps, uniform centre & $+1.4$ & $+1.5$ & $+4.4$ & $+3.8$ & $-0.2$ & $+2.2$ \\
CPI: $T{=}1$, $m{=}64$, $\alpha{=}10$, $J{=}5$, 10 steps, uniform centre & $+1.7$ & $+1.6$ & $+3.6$ & $+3.5$ & $+0.4$ & $+2.1$ \\
CPI: $T{=}1$, $m{=}64$, $\alpha{=}0$, $J{=}5$, 10 steps, uniform centre & $+1.5$ & $+1.4$ & $+4.1$ & $+3.5$ & $+0.1$ & $+2.1$ \\
\midrule
Cluster mean (third batch) & $+1.1$ & $+0.6$ & $+2.2$ & $+2.1$ & $+0.2$ & $+1.2$ \\
Label propagation, $a=0.5$ & $-0.1$ & $+0.4$ & $+0.8$ & $+0.7$ & $-0.8$ & $+0.2$ \\
Label propagation, $a=0.8$ & $-1.2$ & $+0.9$ & $+2.4$ & $+1.7$ & $-1.5$ & $+0.4$ \\
Graph-wide prior only, 1 step & $-1.1$ & $+0.4$ & $+0.5$ & $-1.5$ & $-5.2$ & $-1.4$ \\
Graph-wide prior only, 10 steps & $-17.7$ & $-4.9$ & $-3.7$ & $-15.2$ & $-20.5$ & $-12.4$ \\
\bottomrule
\end{tabular}

\end{table}

\section{CPI, by Graph}
\begin{table*}[h]
\caption{Few-shot accuracy (\%) on the test draws for GraphAny and logistic regression (SGC), with CPI and the other steps. Bold: best step per graph and model.}
\label{tab:cpipergraph}
\centering\small
\begin{tabular}{lrrrrrrrrr}
\toprule
& \multicolumn{7}{c}{GraphAny} & \multicolumn{2}{c}{SGC} \\
\cmidrule(lr){2-8}\cmidrule(lr){9-10}
Graph & Base & +CPI & Shuffled & Global & Mean & LP 0.5 & LP 0.8 & Base & +CPI \\
\midrule
Cora & 55.5 & 58.1 & 42.1 & 33.5 & 57.3 & 56.9 & \textbf{58.1} & 47.3 & \textbf{55.0} \\
CiteSeer & 46.1 & \textbf{49.1} & 33.4 & 28.2 & 48.2 & 46.9 & 47.7 & 40.3 & \textbf{46.5} \\
PubMed & 58.0 & \textbf{59.0} & 47.9 & 44.0 & 58.6 & 58.2 & 58.5 & 49.1 & 49.6 \\
Photo & 76.0 & \textbf{78.4} & 65.1 & 48.5 & 77.7 & 76.5 & 76.8 & 68.8 & \textbf{73.9} \\
Computers & 64.3 & \textbf{65.9} & 50.1 & 40.2 & 65.1 & 65.0 & 65.8 & 56.9 & 61.0 \\
Coauthor CS & 77.9 & \textbf{82.8} & 64.4 & 46.2 & 82.1 & 78.8 & 79.9 & 64.2 & 69.3 \\
Coauthor Physics & 79.3 & \textbf{81.8} & 57.8 & 49.1 & 81.0 & 80.2 & 81.7 & 57.7 & 60.0 \\
Wiki-CS & 52.9 & \textbf{54.9} & 41.5 & 33.6 & 54.7 & 53.6 & 54.5 & 46.6 & \textbf{50.2} \\
Cornell & \textbf{43.1} & 41.3 & 38.5 & 37.3 & 41.5 & 40.2 & 35.0 & 40.4 & 40.8 \\
Texas & \textbf{58.4} & 56.3 & 52.1 & 47.2 & 57.0 & 55.5 & 47.6 & 47.5 & \textbf{52.3} \\
Wisconsin & 50.9 & \textbf{51.0} & 48.0 & 46.3 & 50.3 & 48.0 & 42.9 & 43.6 & \textbf{48.2} \\
Actor & \textbf{20.0} & 19.6 & 18.9 & 18.6 & 19.8 & 19.8 & 19.4 & \textbf{22.0} & 21.8 \\
\midrule
Flickr & 16.3 & \textbf{17.4} & 15.9 & 15.5 & 17.0 & 16.6 & 16.9 & 16.6 & 16.5 \\
ogbn-arxiv & 20.2 & \textbf{27.7} & 17.4 & 15.7 & 25.2 & 22.5 & 25.7 & 25.7 & 31.3 \\
Reddit2 & 81.8 & 82.8 & 71.4 & 54.4 & 82.6 & 84.4 & \textbf{85.6} & 69.4 & 73.7 \\
ogbn-products & 19.8 & \textbf{25.1} & 13.1 & 12.5 & 24.4 & 21.5 & 24.0 & 21.1 & 25.8 \\
\midrule
Mean of 12 & 56.9 & 58.2 & 46.6 & 39.4 & 57.8 & 56.6 & 55.6 & 48.7 & 52.4 \\
Mean of 16 & 51.3 & 53.2 & 42.3 & 35.7 & 52.7 & 51.5 & 51.2 & 44.8 & 48.5 \\
\bottomrule
\end{tabular}

\end{table*}

\section{First Study (CPU)}
The first study compared the four objectives on 11 held-out graphs with pretraining seeds 0--4 and draws 0--9. Its one pre-specified test, \clustergfm{} minus InfoNCE, gave $+1.0$ point (95\% CI 0.4 to 1.6, $p=0.014$, better on 9 of 11 graphs).

\begin{table}[h]
\caption{First study: few-shot accuracy (\%), mean over the 11 held-out graphs. Rank is the mean rank among the eight methods over graphs and $k$. SGC and GCN are trained on the target labels.}
\label{tab:main}
\centering\small
\begin{tabular}{lcccc}
\toprule
Method & $k{=}1$ & $k{=}3$ & $k{=}5$ & Rank \\
\midrule
InfoNCE & 38.3 & 45.6 & 48.8 & 5.7 \\
SupCon & 36.4 & 45.0 & 49.2 & 5.7 \\
VQ & 38.6 & 46.0 & 49.2 & 5.1 \\
ClusterGFM & \textbf{39.0} & \textbf{46.8} & \textbf{49.9} & 4.3 \\
\midrule
Raw inputs & 45.6 & 56.1 & 59.6 & 2.5 \\
Target-only & 39.2 & 48.3 & 52.0 & 4.4 \\
SGC & 37.5 & 50.9 & 56.3 & 3.9 \\
GCN & 33.7 & 46.4 & 51.1 & 4.5 \\
\bottomrule
\end{tabular}

\end{table}

\begin{table}[h]
\caption{First study: Spearman correlation between cluster quality and few-shot accuracy, pooled and within graph. The last column counts graphs with the expected sign. ``Trained only'' leaves out the raw inputs.}
\label{tab:h1}
\centering\small
\begin{tabular}{llrrrr}
\toprule
Embeddings & Metric & $k$ & Pooled $\rho$ & Within-graph $\rho$ & Expected sign \\
\midrule
all & NMI & 1 & $0.89$ & $0.66$ & 11/11 \\
all & Silhouette & 1 & $0.91$ & $0.71$ & 11/11 \\
all & NC1 ratio & 1 & $-0.84$ & $-0.46$ & 10/11 \\
all & NMI & 3 & $0.93$ & $0.69$ & 11/11 \\
all & Silhouette & 3 & $0.92$ & $0.65$ & 10/11 \\
all & NC1 ratio & 3 & $-0.88$ & $-0.46$ & 10/11 \\
all & NMI & 5 & $0.94$ & $0.69$ & 11/11 \\
all & Silhouette & 5 & $0.93$ & $0.63$ & 10/11 \\
all & NC1 ratio & 5 & $-0.91$ & $-0.48$ & 8/11 \\
trained only & NMI & 1 & $0.89$ & $0.63$ & 11/11 \\
trained only & Silhouette & 1 & $0.91$ & $0.68$ & 11/11 \\
trained only & NC1 ratio & 1 & $-0.84$ & $-0.44$ & 9/11 \\
trained only & NMI & 3 & $0.92$ & $0.66$ & 11/11 \\
trained only & Silhouette & 3 & $0.92$ & $0.62$ & 10/11 \\
trained only & NC1 ratio & 3 & $-0.88$ & $-0.43$ & 8/11 \\
trained only & NMI & 5 & $0.94$ & $0.66$ & 11/11 \\
trained only & Silhouette & 5 & $0.92$ & $0.60$ & 10/11 \\
trained only & NC1 ratio & 5 & $-0.90$ & $-0.45$ & 8/11 \\
\bottomrule
\end{tabular}

\end{table}

\begin{table}[h]
\caption{First study: five-shot accuracy (\%) on each held-out graph. Bold: best of the four pretraining objectives.}
\label{tab:pergraph}
\centering\small
\begin{tabular}{lrrrrrrrr}
\toprule
Graph & Raw inputs & SGC & GCN & Target-only & InfoNCE & SupCon & VQ & ClusterGFM \\
\midrule
Actor & 21.6 & 21.5 & 21.7 & 21.2 & 21.3 & 20.4 & 21.4 & \textbf{21.4} \\
CiteSeer & 63.6 & 51.5 & 58.4 & 50.6 & 40.1 & \textbf{43.0} & 40.2 & 42.8 \\
Coauthor CS & 88.6 & 77.0 & 89.0 & 77.6 & 72.8 & 73.9 & 73.5 & \textbf{75.7} \\
Computers & 64.0 & 69.6 & 39.0 & 64.8 & 66.0 & 58.8 & 66.1 & \textbf{66.8} \\
Cora & 63.8 & 57.6 & 69.1 & 61.8 & 52.0 & 43.3 & 52.8 & \textbf{53.0} \\
Cornell & 49.5 & 46.7 & 40.6 & 26.2 & 30.6 & \textbf{37.3} & 31.1 & 32.0 \\
Photo & 74.8 & 81.2 & 57.3 & 78.9 & \textbf{83.5} & 71.0 & 82.4 & 82.1 \\
PubMed & 66.4 & 56.4 & 65.6 & 60.2 & 50.7 & \textbf{57.9} & 52.3 & 53.8 \\
Texas & 54.6 & 52.0 & 41.2 & 39.8 & 29.2 & \textbf{49.0} & 29.6 & 29.5 \\
Wiki-CS & 53.8 & 56.3 & 38.3 & 59.6 & \textbf{58.3} & 43.9 & 58.2 & 58.2 \\
Wisconsin & 54.7 & 50.0 & 42.4 & 31.0 & 32.5 & \textbf{42.7} & 32.9 & 33.5 \\
\bottomrule
\end{tabular}

\end{table}

\end{document}